\documentclass{IEEEoj-data}
\usepackage{cite}
\usepackage{amsmath,amssymb,amsfonts}
\usepackage{algorithmic}
\usepackage{graphicx,color}
\usepackage{textcomp}
\usepackage{hyperref}
\usepackage{balance}
\def\BibTeX{{\rm B\kern-.05em{\sc i\kern-.025em b}\kern-.08em
    T\kern-.1667em\lower.7ex\hbox{E}\kern-.125emX}}
\AtBeginDocument{\definecolor{ojcolor}{cmyk}{0.93,0.59,0.15,0.02}}

\usepackage[table]{xcolor}
\usepackage[dvipsnames]{xcolor}
\usepackage{array}
\usepackage{booktabs}
\usepackage{multirow}
\usepackage{multicol}

\definecolor{TableNavy}{HTML}{17365D}
\definecolor{TableStripe}{HTML}{F2F6FA}
\definecolor{TableHighlight}{HTML}{E5F2E8}
\definecolor{TableGreen}{HTML}{246B3C}

\renewcommand{\baselinestretch}{0.985}

\begin{document}

\title{\textcolor{black}{Descriptor:} \textcolor{ieeedata}{\textit{Multimodal Unstructured Drive}} (MUDrive)}

\author{Timothy Ross\authorrefmark{1}, Julia Boone\authorrefmark{1} (GRADUATE STUDENT MEMBER, IEEE), Yagiz Doner\authorrefmark{1}, Fatemeh Afghah\authorrefmark{1} (SENIOR MEMBER, IEEE)}
\affil{Clemson University, Department of Electrical and Computer Engineering, Clemson SC 29634}
\corresp{CORRESPONDING AUTHOR: Julia Boone (e-mail: jcboone@clemson.edu).}
\authornote{The authors contributed equally to this article. \\
Acknowledgment: This work was supported by Clemson University’s Virtual Prototyping of Autonomy Enabled Ground Systems (VIPR-GS), under Cooperative Agreement W56HZV-21-2-0001 with the US Army DEVCOM Ground Vehicle Systems Center (GVSC). DISTRIBUTION A. Approved for public release; distribution unlimited. OPSEC \#: 10374
}
\markboth{DESCRIPTOR: Multimodal Unstructured Drive (MUDrive)}{T. Ross et al.}

\begin{abstract}
Research in autonomous driving has largely focused on structured, on-road environments in densely populated urban areas, leaving off-road autonomy comparatively underexplored despite its importance for applications such as search and rescue, agriculture, and defense. Progress in developing solutions for off-road autonomy is heavily constrained by the high cost, safety risks, and limited coverage of real-world off-road data collection, particularly for rare terrain-induced failure cases. To address these challenges, we introduce MUDrive, a large-scale synthetic multimodal dataset for off-road autonomous driving generated in the Unity3D engine. MUDrive provides synchronized data from multiple RGB cameras, LiDAR, GPS, and IMU sensors across hundreds of long-horizon driving sequences spanning seven distinct off-road biomes, including forests, deserts, snow, and savannah environments. Each sequence features continuous changes in weather and lighting, enabling the study of temporal distribution shift and delayed terrain-induced failures. In addition to environmental diversity, MUDrive includes sequence-level annotations for collision events, terrain-induced immobilization, and weather-associated sensor blockages, supporting research in risk-aware planning and robustness evaluation. By combining long-duration temporal coverage, multimodal sensing, and procedurally generated terrain diversity, MUDrive provides a benchmark designed for systematic evaluation of learning-based autonomous driving models in unstructured, safety-critical environments. MUDrive is available at \href{https://doi.org/10.21227/6vyn-cg61}{https://doi.org/10.21227/6vyn-cg61}.
\ 
 \\ 
 {\textcolor{ieeedata}{\abstractheadfont\bfseries{IEEE SOCIETY/COUNCIL}}}     IEEE Intelligent Transportation Systems Society (ITSS)\\  
 \\
 {\textcolor{ieeedata}{\abstractheadfont\bfseries{DATA DOI/PID}}}     \href{https://doi.org/10.21227/6vyn-cg61}{doi:10.21227/6vyn-cg61}\\ 
  
 {\textcolor{ieeedata}{\abstractheadfont\bfseries{DATA TYPE/LOCATION}}}  Multimodal time-series data, including RGB images, LiDAR point clouds, GNSS coordinates, IMU measurements, and sequence-level annotations; multiple synthetic locations

\end{abstract}


\maketitle

\section*{BACKGROUND} 

\begin{table*}[ht]
\caption{Summary of relevant driving datasets}
\label{tab:driving_datasets}
\centering
\renewcommand{\arraystretch}{1.15}
\arrayrulecolor{TableNavy}
\begin{tabular}{|m{3cm}|m{1.2cm}|m{1.2cm}|m{1.5cm}|m{1.7cm}|m{1.5cm}|m{1.7cm}|m{1.8cm}|}
\hline
\rowcolor{TableNavy}
\color{white}{\centering \textbf{Dataset}\par} &
\color{white}{\centering \textbf{Off-Road}\par} &
\color{white}{\centering \textbf{Real}\par} &
\color{white}{\centering \textbf{Cont. Scenes}\par} &
\color{white}{\centering \textbf{Long Scenes} (1 min +)\par} &
\color{white}{\centering \textbf{Differing Weather}\par} &
\color{white}{\centering \textbf{Differing Lighting}\par} &
\color{white}{\centering \textbf{Dynamic Terrain}\par} \\ \hline

\rowcolor{TableStripe}
CaT \cite{Dataset_CaT} & \checkmark & \checkmark & & \checkmark & & \checkmark & \\ \hline
GO \cite{Dataset_GO} & \checkmark & \checkmark & & \checkmark & & & \\ \hline
\rowcolor{TableStripe}
RELLIS-3D \cite{dataset_RELLIS} & \checkmark & \checkmark & \checkmark & \checkmark & & & \\ \hline
KITTI-360 \cite{dataset_KITTI-360} & & & & & \checkmark & & \\ \hline
\rowcolor{TableStripe}
SHIFT \cite{dataset_SHIFT} & & & \checkmark & \checkmark & \checkmark & \checkmark & \\ \hline
AIODrive \cite{dataset_AIODrive} & & & & & \checkmark & \checkmark & \\ \hline
\rowcolor{TableStripe}
SCOPE \cite{dataset_SCOPE} & & & & & \checkmark & \checkmark & \\ \hline
CarlaScenes \cite{Dataset_CarlaScenes} & & & & & \checkmark & \checkmark & \\ \hline
\rowcolor{TableStripe}
KITTI \cite{Dataset_KITTI} & & \checkmark & & & \checkmark & & \\ \hline
nuScenes \cite{Dataset_nuScenes} & & \checkmark & & & \checkmark & \checkmark & \\ \hline
\rowcolor{TableStripe}
Waymo OPEN \cite{Dataset_Waymo_Open} & & \checkmark & & & \checkmark & \checkmark & \\ \hline
BDD100K \cite{Dataset_BDD100K} & & \checkmark & & & \checkmark & \checkmark & \\ \hline
\rowcolor{TableStripe}
OmniHD-Scenes \cite{Dataset_OmniHD-Scenes} & & \checkmark & & & \checkmark & \checkmark & \\ \hline
Ithaca365 \cite{Dataset_Ithaca-365} & & \checkmark & & \checkmark & \checkmark & \checkmark & \\ \hline
\rowcolor{TableStripe}
PhysicalAI-Autonomous-Vehicles (NVIDIA) \cite{Dataset_NVIDIA} & & \checkmark & & & \checkmark & \checkmark & \\ \hline
TartanDrive 2.0 \cite{Dataset_TartanDrive2} &
\checkmark & \checkmark &  & &
\checkmark & \checkmark & \\ \hline

\rowcolor{TableHighlight}
\textcolor{TableGreen}{\textbf{MUDrive (ours)}} &
\textcolor{TableGreen}{\checkmark} & &
\textcolor{TableGreen}{\checkmark} &
\textcolor{TableGreen}{\checkmark} &
\textcolor{TableGreen}{\checkmark} &
\textcolor{TableGreen}{\checkmark} &
\textcolor{TableGreen}{\checkmark} \\ \hline

\end{tabular}
\end{table*}

Autonomous driving research has progressed rapidly over the past decade, largely driven by the availability of large-scale multimodal datasets collected in structured urban environments. Benchmarks such as KITTI \cite{Dataset_KITTI}, nuScenes \cite{Dataset_nuScenes}, Waymo Open \cite{Dataset_Waymo_Open}, and BDD100K \cite{Dataset_BDD100K} have enabled major advances in perception, prediction, and planning for on-road autonomous vehicles. However, these datasets primarily focus on structured road networks with well-defined lanes, traffic rules, and relatively predictable surface conditions. In contrast, off-road autonomous driving remains underrepresented despite its importance in applications such as agriculture \cite{av_ag}, forestry \cite{av_forestry}, disaster response \cite{av_dis}, environmental monitoring \cite{av_monitor}, and defense operations \cite{av_defense}. This lack of off-road driving data exists in part due to the challenges associated with its collection \cite{off_road_challenge}. Unlike urban environments, off-road terrains can present a large quantity of potential driving trajectories across numerous surfaces where traversability is not guaranteed. Additionally, environmental conditions vary rapidly and vehicle failure modes are often governed by the physical interaction with deformable or low-friction surfaces in such varied conditions. As a result, models trained on conventional on-road datasets often struggle to generalize to off-road conditions, particularly under distribution shifts in weather, lighting, and terrain composition. Furthermore, collecting real-world off-road data can be cost-prohibitive and operationally challenging, as it often involves specialized platforms, difficult terrain access, and elevated risk of vehicle damage or safety incidents.

From this, it is clear that a key barrier to progress in off-road autonomy is the lack of large-scale, multimodal, and temporally continuous datasets that capture the diversity and dynamics of natural terrain. While off-road datasets exist, they are typically limited in one or more aspects. For example, some datasets only include short temporal sequences (such as twenty second captures), which restrict the study of long-horizon planning, failure accumulation, and adaptation to gradually changing environmental conditions. Many contain static environmental conditions and do not encapsulate dynamic weather and lighting conditions, preventing evaluation under continuous and sometimes rapid distribution shift. Terrain diversity is also typically limited in current off-road datasets, only focusing on a single site or biome. Lastly, many do not contain synchronized multimodal sensing data (such as RGB, LiDAR, IMU, GPS, etc), which limits the ability to study sensor fusion and full-stack autonomy in physically grounded off-road scenarios.

To address these challenges, we present MUDrive, a large-scale synthetic multimodal unstructured dataset for off-road autonomous vehicles generated using a high-fidelity Unity-based simulation platform. MUDrive is designed specifically to model the spatiotemporal complexity and environmental variability characteristic of off-road driving. The dataset includes synchronized data from multiple RGB cameras, LiDAR, GPS, and IMU sensors across short, medium, and long-duration driving sequences in procedurally generated terrains. Unlike most existing benchmarks, MUDrive captures dynamic transitions in weather and lighting, enabling the study of perception and control robustness under continuous distribution shift. In addition to environmental diversity, MUDrive explicitly models vehicle-terrain interaction failures, including collisions and terrain-induced epistemic failures (such as loss of traction or slope-induced immobility). These events are labeled at the sequence level, supporting research in risk-aware planning, failure prediction, and robustness evaluation, which are areas that are especially critical for safety in off-road deployments.

The main contributions of this paper are:

\begin{itemize}
    \item \textbf{Off-road Driving Simulation Framework} We develop a procedural, seed-controlled terrain generation framework within Unity3D that produces reproducible yet highly diverse off-road environments spanning multiple biomes, surface types, and vegetation distributions. Our simulator supports continuous variation in weather and lighting conditions within the same sequence, enabling the study of perception and planning robustness under realistic environmental distribution shifts. Alongside the simulator, we design a real-time client–server data streaming architecture that enables efficient recording of long-duration multimodal sensor data without degrading simulation performance.
    \item \textbf{Benchmark Development} We present MUDrive, a large-scale synthetic multimodal off-road driving dataset with synchronized RGB, LiDAR, GPS, and IMU data across long-horizon sequences. Data is collected from procedurally generated, seed-controlled terrains spanning multiple biomes, enabling reproducible yet diverse environments with virtually unlimited spatial variation. MUDrive also includes explicit labels for off-road-specific failures and weather-associated faults, supporting research in risk-aware autonomy.
\end{itemize}

\begin{figure*}[ht!]
    \centering
    \includegraphics[width=0.6\linewidth]{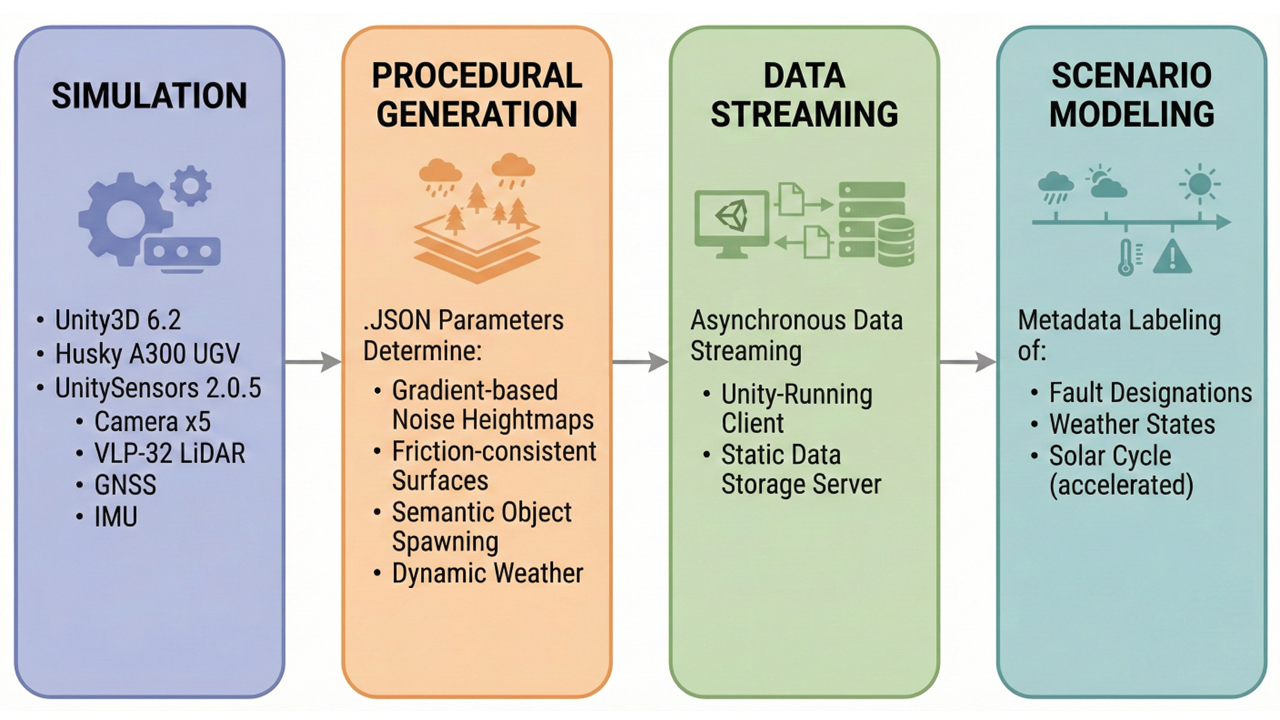}
    \caption{Overview of the MUDrive data generation framework. Procedural configuration inputs, including random seed, biome selection, and weather parameters, guide Unity-based simulation of layered off-road environments with terrain heightmaps, surface materials, vegetation, and dynamic weather. A vehicle agent equipped with multimodal sensors (RGB cameras, LiDAR, GPS, IMU) collects synchronized data, which is organized into the MUDrive dataset along with metadata and sequence-level failure annotations. 
    }
    \label{fig:overall_generation_figure}
\end{figure*}

\section*{COLLECTION METHODS AND DESIGN} 

MUDrive is generated through a scalable simulation and data streaming pipeline designed to produce long-horizon, multimodal off-road driving sequences under dynamically changing environmental conditions. The pipeline consists of four main components: sensor simulation, procedural environment generation, scenario modeling, and real-time multimodal data collection. This process is summarized in Figure \ref{fig:overall_generation_figure}.

\subsection*{Simulation Platform and Sensor Modeling}


We build our data generation framework within the Unity3D (6.2) game engine using the open-source UnitySensors(2.0.5) \cite{UnitySensors2025} package. This package integrates 3D Lidar, various camera, IMU, and GNSS sensors into Unity3D, enabling physically grounded simulation of multiple sensing modalities commonly used in autonomous vehicles. In our simulator, each simulated vehicle is equipped with five RGB cameras (front, back, left, right, overhead) for multi-view vision sensor data collection, a LiDAR sensor (modeled after the Velodyne VLP-32 sensor) for 3D point cloud data collection, a GNSS/GPS module for global positioning, and an IMU sensor for inertial and motion dynamics.

During data collection, we utilize AutoDrive Simulator's \cite{autodrive} Clearpath Robotics Husky A300 robot model, which is a small rover-style unmanned ground vehicle (UGV). We utilize AutoDrive's default values for parameters that influence the Husky's dynamics (vehicle mass, wheel mass, wheel radius, suspension distance, etc). We also use AutoDrive Simulator's vehicle controller to teleoperate the vehicle.

\subsection*{Procedural Environment Generation}



On-road and off-road datasets are both often limited in their intra-domain variance (e.g., across different parking lot configurations) and their inter-domain diversity (e.g., between highways and parking lots). In this study, we solve this issue by utilizing a seed-based procedural terrain generation pipeline that maps numerical and categorical input parameters into a physically realizable terrain. Each collection of parameters is designed to replicate a real-world biome. By deriving the terrain topology, including the distribution of vegetation and other objects, from a deterministic seed value, this generator can produce virtually infinite semantically identical yet spatially distinct environments.

It is necessary to briefly clarify the capabilities of Unity’s native terrain system. Unity’s terrain system provides a heightmap-based representation for creating large-scale landscapes, supporting elevation sculpting, texture painting, and the placement of vegetation such as trees and grass. While these tools facilitate the creation of highly-realistic environments, they are characterized by significant time investments by a skilled human. These characteristics make manual terrain authoring unideal for extensive autonomous vehicle evaluation where environment variance is critical. In addition, current generative approaches such as 3D-GPT \cite{3DGPT} and SceneX \cite{SceneX} take significant time to generate and do not generate at the scale required for long-duration evaluation. To solve this, we create an overhead framework to instruct Unity's terrain system to deterministically generate customized biomes through a manually-refined set of input parameters. When combined with an assortment of other Unity subsystems to create surface friction and environment conditions, we are able to generate environments that are realistic, large-scale, and require minimal time overhead. In our work, we specifically break the generation of terrains into four key components: heightmaps, surfaces, objects, and environmental conditions. We detail here what each component does and how we utilize them for our procedural generation pipeline.

\noindent \textbf{Heightmaps.} Heightmap diversity introduces large-scale variation in terrain elevation, slope, and surface curvature, enabling the simulation of hills, valleys, embankments, and uneven ground typical of natural off-road environments. In our work, Unity’s heightmap-based terrain engine allows us to procedurally generate terrain elevations using a seeded Perlin or Simplex noise formulation. Perlin and Simplex noise are both gradient-dependent, which results in smooth, spatially coherent variations that resemble natural elevation patterns. Using Perlin noise formulation for terrain generation is a commonly used approach \cite{adaptive_perlin,noise_game_perlin,beginner_terrain_perlin,procedural_terrain_perlin}, while Simplex noise shares significant conceptual overlap and is occasionally preferred for visual preferences. By manipulating the noise frequency or scale and adding additional noise fractal or domain warping, heightmap generation can be significantly diversified.


\noindent \textbf{Surfaces.} On-road terrains differ greatly from off-road in that, under normal environmental conditions, every paved route is considered traversable. In unstructured off-road environments, the traversability of a candidate path is contingent upon the topographic gradient and the friction between the vehicle’s
tires and the terrain surface. In our work, we replicate the effects of different surface structures within Unity3D via height value with blending factors to create realistic transitions. Each surface contains a unique tangential and perpendicular friction to ensure physical consistency between the same material (such as sand) in different environments. These friction values serve as a multiplier for the stiffness value of each wheel's WheelFrictionCurve, a proprietary Unity data structure that determines the friction properties of each Unity WheelCollider.

\noindent \textbf{Objects.} After terrain geometry and surface materials are generated, we procedurally populate the environment with vegetation and environmental detail objects. Using terrain-aligned texture or layer indices as semantic masks, our system spawns trees and small-scale details (grass, shrubs, ground clutter, etc) according to biome-specific configuration parameters. Placement routines are modular and driven by user-defined density, size, distribution, and object-type rules, ensuring that objects appear only in physically plausible regions (for example, vegetation on soil rather than rock or water). This material-aware spawning process increases environmental realism while preserving consistency between terrain appearance and obstacle distribution. Unity's colliders system, which are responsible for physics-based object and LiDAR raycast collisions, are rendered as capsules or boxes associated with their visual appearance instead of meshes to permit a larger quantity of objects to be rendered. Due to their datatype, detail objects (grass, shrubs) do not have colliders.

\noindent \textbf{Environmental conditions.} To model realistic distribution shifts within long-horizon sequences, we implement a deterministic weather and illumination controller in Unity. At the start of each sequence, the global directional light is randomized (via a seed) to vary opposing sun and moon position. The sun and moon angle is then incrementally rotated over time to simulate gradual lighting change. The transition from day-to-night is accompanied by the interpolation of temporal-specific lighting and weather conditions (e.g., cloud color) to ensure real-world authenticity. Weather is modeled as a discrete-state process evaluated at fixed intervals, where transitions occur probabilistically and are smoothed using time-based interpolation. Rain is represented through a particle system, fog through Unity’s global fog density, and wind through a configurable wind zone; cloud opacity is adjusted via material alpha to visually reflect weather intensity. This design enables continuous, physically plausible transitions in environmental conditions within a single driving sequence.

\subsection*{Real-Time Multimodal Data Streaming}

\begin{figure}
    \centering
    \includegraphics[width=\linewidth]{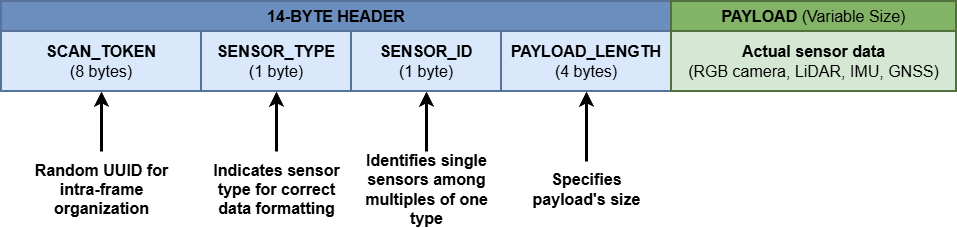}
    \caption{Packet format for MUDrive’s real-time sensor streaming. A 14-byte header encodes a per-frame scan token (UUID), sensor type/ID, and payload length, followed by a variable-size payload containing synchronized multimodal sensor data.}
    \label{fig:packet_dia}
\end{figure}

Generating long-horizon multimodal data introduces significant memory and I/O challenges as storing all synthetically created sensor data in RAM for the duration of a scene degrades physics engine and data generation performance. Alternatively, writing synthesized data to disk during a scene causes frequent, lengthy delays. To address this, we implement a client–server streaming architecture between two machines, where one machine is running the Unity off-road driving simulation and the other stores the collected data. The data streaming pipeline uses a unique half-duplex, asynchronous communication protocol between a Unity-running client and a static data storage server instantiated in Python using the socket library. Each frame recorded from Unity3D by the client is encapsulated into a packet with a unique 14-byte header and a payload of the sensor data. Within each header, the frame is assigned a randomly generated Universally Unique Identifier (UUID), a scan token that is utilized on the server's side to help organize the intra-frame sensor readings, an associated sensor type byte that ensures the data is properly formatted based on the type of sensor being sent, and a sensor ID that is used when there are multiples of a particular sensor type (primarily RGB cameras) that need to be distinguished between. This packet format is shown in Figure \ref{fig:packet_dia}.

Communication begins with an initialization packet containing the sequence UUID, streaming parameters (scan frequency and frame count), and scenario metadata such as weather and lighting conditions. Sensor data packets are then buffered in memory for short intervals before being transmitted to the server, preventing simulation slowdowns during computationally intensive scenes (caused by things such as heavy weather or dense object rendering). Once the total number of frames has been processed on the server side, the user is prompted for a fault designation. The fault designation marks the end of that sequence. After receiving a final acknowledgment packet from the server indicating a fault designation was chosen, the car object is relocated, the weather is randomized, and a new sequence is started with a new initialization packet. This allows for seamless and continuous simulation in the current environment with varied environmental conditions.

\subsection*{Scenario Modeling}

Unlike many existing datasets that capture short or static driving segments, MUDrive emphasizes long-duration sequences with evolving environmental conditions. During a single driving episode, weather intensity, lighting direction, and terrain interaction may change continuously. While each sequence has an associated meta-data file, sequences are also manually annotated with event-level fault designations. The event-level designations include: \textbf{benign}, in which the vehicle had normal traversal and experienced no collisions, \textbf{collision}, in which the vehicle had abnormal traversal and experienced collisions with objects in the scene, \textbf{epistemic failure}, in which the vehicle experienced terrain-induced immobilization (such as entrapment upon encountering a slope or low-friction surface) or navigational divergence, where the vehicle selects a candidate path that exceeds physical or tractive capabilities, \textbf{water}, in which the vehicle was immobilized by driving through a water plane, and \textbf{weather-associated failure}, in which a collision occurred during adverse weather or poor lighting conditions.

MUDrive incorporates both static and dynamic weather conditions, categorized by sequence duration. While short, medium, and long-duration sequences feature static weather, dynamic transitions, occurring over approximately 60 seconds, are reserved for medium and long-duration sequences. The dataset comprises five distinct environmental states: \textbf{Clear}, characterized by minimal cloud cover and negligible wind, \textbf{Foggy}, in which visibility is significantly limited, \textbf{HeavyRain}, defined by dense precipitation that obstructs camera views and a substantial increase in wind, \textbf{LightRain}, featuring moderate rain that lightly obstructs visibility and a slight increase in wind, and \textbf{Scattered}, consisting of moderate cloud distribution. The dataset distribution is weighted toward clear conditions, reflecting a baseline of minimal atmospheric interference. Environmental conditions are stochastically initialized for each sequence, ensuring generated conditions are semantically and geologically appropriate for a chosen environment.

Finally, MUDrive encompasses sequences representing every time of the day. Labels are provided based upon solar elevation angle ($\theta$), where $0^{\circ}$ denotes the horizon at sunrise. The classifications are defined as follows: \textbf{Day} ($10^{\circ} < \theta \leq 170^{\circ}$), \textbf{Dusk} ($170^{\circ} < \theta \leq 190^{\circ}$), \textbf{Night} ($190^{\circ} < \theta \leq 350^{\circ}$), and \textbf{Dawn} ($350^{\circ} < \theta \leq 10^{\circ}$). Sequences containing multiple different classifications are listed within the meta-data in order of appearance (e.g., "Night, Dawn"). For the majority of sequences, initial solar position is randomized and progresses with an acceleration factor of 10x relative to real-world rates. This is a configurable parameter and is chosen to display changing lighting conditions within the sequence's limited temporal window.

\begin{figure}
    \centering
    \includegraphics[width=1.0\linewidth]{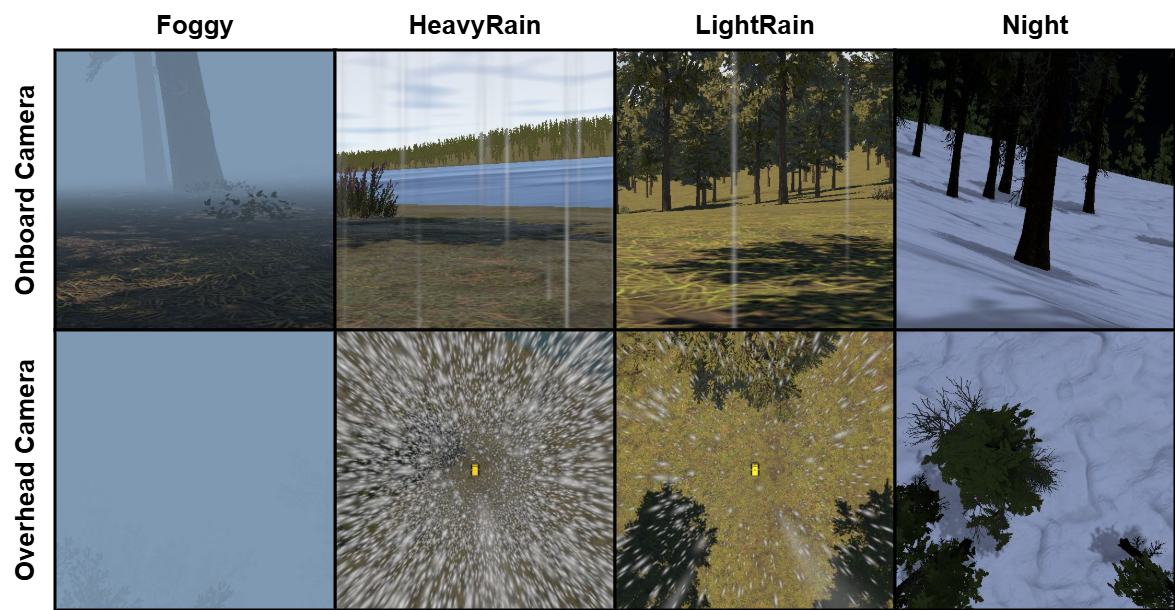}
    \caption{Representative MUDrive scenes illustrating environmental diversity and adverse weather conditions. Examples introduce substantial visual variability and degradation and include fog, rain, and an absence of lighting across forested, and lakeside settings, shown from both ego-view and overhead perspectives.}
    \label{fig:adverse_weather}
\end{figure}

The lighting and weather variability introduced here can constitute adverse weather conditions if they induce significant perceptual degradation. The Foggy, HeavyRain, and LightRain weather conditions, as well as the Night lighting condition, are determined significant enough to constitute a weather-associated failure fault designation. Figure \ref{fig:adverse_weather} demonstrates how these conditions affect a multi-camera perception system.

\subsection*{Dataset Statistics}

Through this, we create the MUDrive dataset. MUDrive comprises seven distinct environments, each containing 150 short (20 s), 15 medium (180 s), and 2 long-duration (1,500 s) sequences. Sampled at a frequency of 2 Hz, the complete dataset encompasses more than 120,000 discrete frames. These seven environments introduce challenges unique to unstructured, off-road navigation. These biomes are shown in Figure \ref{fig:all_envs} and defined as follows:

\begin{figure*}
    \centering
    \includegraphics[width=0.9\linewidth]{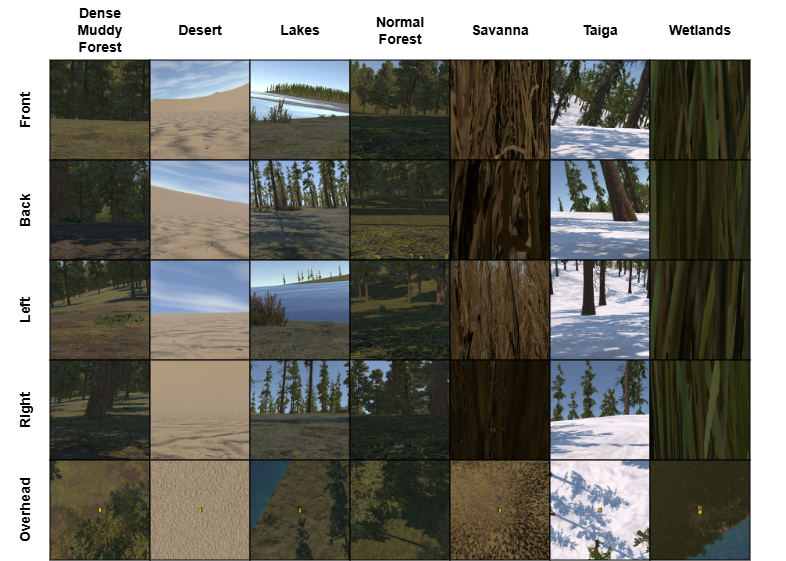}
    \caption{RGB camera perspectives from all seven environments}
    \label{fig:all_envs}
\end{figure*}

\begin{itemize}
    \item \textbf{DenseMuddyForest}: A high-density, forest biome characterized by gradual but significant elevation gradients and low-elevation mud deposits.
    \item \textbf{Desert}: An arid landscape defined by high-relief sand dunes. Challenges vehicle traversal due to extreme tractive limitations on non-cohesive sand and path-planning within a topographically featureless environment.
    \item \textbf{Lakes}: A temperate woodland biome dominated by large bodies of water. Water-hazard avoidance remains critical as a potential unrecoverable failure.
    \item \textbf{NormalForest}: A temperate woodlands characterized by moderate tree density and sparse vegetation. Serves as a baseline for object detection and traversal tasks.
    \item \textbf{Savanna}: A grassland biome comprising of tall, dense vegetation that obscures embedded rocky obstacles. Limited onboard visibility tests object recognition of overhead camera.
    \item \textbf{Taiga}: A subarctic forest characterized by high-relief topography and extreme tractive limitations. At low elevations, mud deposits create significant risk of entrapment.
    \item \textbf{Wetlands}: A humid domain featuring tall, dense grass and persistent shallow water beds. Limited onboard visibility tests scene segmentation of overhead camera. Like the Lakes biome, water failure is a potential unrecoverable failure.
\end{itemize}

Collision, epistemic, and weather-associated failures are considered recoverable failures, as the vehicle maintains the capability to re-plan and execute an alternative trajectory. Alternatively, water failures are considered unrecoverable failures. Upon the initiation of a water failure, vehicle control is deactivated and the primary perception sensors (including on-board camera and LiDAR) are rendered non-functional. The GNSS sensor, IMU sensor, and overhead camera remain operational for the duration of the sequence. The environments are generated by human-refined input parameters described in Section 3.2 that are stored within a .JSON file. The environments are regenerated with a new, randomized seed once every few sequences to maintain domain variance. Table \ref{tab:env_tod} summarizes the distribution of MUDrive sequences across off-road biomes, fault types, time-of-day categories, and weather conditions, illustrating both the environmental diversity of the dataset and the inclusion of off-road–specific failure modes such as terrain-induced immobilization and weather-associated perception degradation.




\setlength{\tabcolsep}{3.5pt} 
\begin{table}[h]
  \caption{Distribution of sequences by fault, time of day and weather. Weather designations involving multiple states (e.g., "Clear, Foggy") denote bidirectional transitions between those respective conditions. 
  }
  \label{tab:env_tod}
  \centering
  \begin{tabular}{llccccccc}
    \toprule
    & & \rotatebox{90}{\textbf{DenseMuddyForest}} & \rotatebox{90}{\textbf{Desert}} & \rotatebox{90}{\textbf{Lakes}} & \rotatebox{90}{\textbf{NormalForest}} & \rotatebox{90}{\textbf{Savanna}} & \rotatebox{90}{\textbf{Taiga}} & \rotatebox{90}{\textbf{Wetlands}} \\
    \midrule
    \multirow{5}{*}{\rotatebox{90}{Faults}}
    & Benign & 120 & 143 & 103 & 110 & 112 & 106 & 92 \\
    & Collision & 14 & 0 & 12 & 17 & 21 & 11 & 0 \\
    & Epistemic & 5 & 24 & 2 & 0 & 0 & 31 & 0 \\
    & Water & 0 & 0 & 37 & 0 & 0 & 0 & 75 \\
    & Weather & 28 & 0 & 13 & 40 & 34 & 19 & 0 \\
    \midrule
    \multirow{4}{*}{\rotatebox{90}{Lighting}} 
    & Day & 75 & 76 & 69 & 95 & 66 & 66 & 64 \\
    & Night & 70 & 58 & 71 & 59 & 75 & 75 & 72 \\
    & Dusk/Dawn & 17 & 28 & 23 & 9 & 19 & 19 & 30 \\
    & Mixed & 5 & 5 & 4 & 4 & 7 & 7 & 1 \\
    \midrule
    \multirow{14}{*}{\rotatebox{90}{Weather Conditions}}
    & Clear & 113 & 120 & 109 & 68 & 88 & 107 & 99 \\
    & Clear, Foggy & 0 & 0 & 2 & 0 & 1 & 4 & 1 \\
    & Clear, HeavyRain & 0 & 0 & 0 & 1 & 0 & 0 & 2 \\
    & Clear, LightRain & 2 & 0 & 3 & 1 & 0 & 0 & 1 \\
    & Clear, Scattered & 1 & 10 & 0 & 5 & 1 & 3 & 1 \\
    & Foggy & 9 & 0 & 9 & 22 & 22 & 27 & 9 \\
    & Foggy, HeavyRain & 1 & 0 & 0 & 0 & 0 & 0 & 0 \\
    & Foggy, LightRain & 0 & 0 & 1 & 0 & 0 & 0 & 0 \\
    & Foggy, Scattered & 0 & 0 & 0 & 3 & 0 & 0 & 0 \\
    & HeavyRain & 15 & 0 & 16 & 23 & 19 & 0 & 14 \\
    & HeavyRain, LightRain & 0 & 0 & 0 & 1 & 0 & 0 & 0 \\
    & LightRain & 13 & 0 & 11 & 21 & 18 & 0 & 11 \\
    & LightRain, Scattered & 1 & 0 & 0 & 0 & 0 & 0 & 0 \\
    & Scattered & 12 & 37 & 16 & 22 & 18 & 26 & 29 \\
    \bottomrule
  \end{tabular}
\end{table}

\section*{VALIDATION AND QUALITY} 

\subsection*{Sensor Quality} MUDrive was generated using simulated sensors provided by the UnitySensors \cite{UnitySensors2025} package within the Unity3D environment. The recorded modalities include rendered RGB camera images, LiDAR point clouds, GNSS coordinates, and IMU measurements. These measurements are derived from the simulated environment and vehicle motion and are therefore subject to the characteristics and limitations of the underlying simulation. In particular, the simulated LiDAR measurements depend on the scene geometry and colliders, while GNSS and IMU measurements reflect the simulated vehicle state and sensor implementation. Consequently, the dataset is intended to support the development and evaluation of off-road autonomy methods in simulation; the measurements should not be assumed to reproduce all sources of error present in physical sensors.

\subsection*{Automated Label Creation}

To obtain dense semantic annotations for MUDrive scenes, we utilize the Segment Anything Model 3 (SAM3) \cite{carion2025sam3} as an automated labeling baseline across all camera views and environments. Unlike earlier segmentation models trained on fixed label sets, SAM3 employs a prompt-driven, class-agnostic formulation that enables flexible segmentation of arbitrary regions without task-specific retraining, making it well suited to unstructured off-road environments characterized by irregular terrain, dense vegetation, and gradual material transitions. To assess sensitivity to prompt specificity, we query SAM3 using two complementary prompt sets: concise class tokens (e.g., grass, tree trunk, dirt, vehicle) and descriptive natural-language phrases that capture broader visual context (e.g., tree trunks and branches in the scene, grass patches and ground vegetation, muddy ground or wet mud). Predicted instances are post-processed using a two-stage non-maximum suppression (NMS) scheme \cite{nms_source}, applied first class-wise and then globally, to reduce duplicate detections in cluttered scenes. For retained instances, instance masks are used to derive YOLO-style bounding box annotations with confidence scores and rendered visualizations of these masks are retained for qualitative inspection. Segmentation is performed uniformly across all camera viewpoints and full driving sequences, enabling large-scale, temporally consistent semantic labeling. This automated pipeline provides scalable semantic supervision for downstream perception and robustness experiments, allows us to evaluate if SAM3 can overcome a key challenge in large-scale off-road datasets where manual annotation is infeasible due to scene complexity and environmental variability.

\subsection*{Annotation Free Validation}

\begin{table*}[ht!]
    \centering
    \caption{Prompt-specific segmentation metrics across off-road biomes 
    }
    \label{tab:biome_metrics}
    \begin{tabular}{|l|ccc|ccc|}
        \hline
        \multirow{2}{*}{\textbf{Biome}} 
        & \multicolumn{3}{c|}{\textbf{Class-Token Prompts}} 
        & \multicolumn{3}{c|}{\textbf{Phrase-Based Prompts}} \\
        \cline{2-7}
        & \textbf{Boxes/Frame} & \textbf{IoU} & \textbf{MeanConf}
        & \textbf{Boxes/Frame} & \textbf{IoU} & \textbf{MeanConf} \\
        \hline
        \textbf{NormalForest}     & 48.1428 & 0.7465 & 0.2831 & 34.6303 & 0.7450 & 0.2562 \\
        \textbf{DenseMuddyForest} & 57.9053 & 0.7262 & 0.2672 & 41.4511 & 0.7329 & 0.2755 \\
        \textbf{Lakes}            & 51.2287 & 0.7435 & 0.2311 & 32.1349 & 0.7274 & 0.2524 \\
        \textbf{Desert}           &  3.3943 & 0.9013 & 0.2312 &  7.4891 & 0.8852 & 0.4327 \\
        \textbf{Savanna}          &  4.9533 & 0.9080 & 0.2391 &  4.0167 & 0.8782 & 0.2157 \\
        \textbf{Wetlands}         &  9.8625 & 0.8660 & 0.1804 &  2.7540 & 0.8200 & 0.1701 \\
        \textbf{Taiga}            & 30.9855 & 0.7620 & 0.2905 & 24.9798 & 0.7174 & 0.2988 \\
        \hline
    \end{tabular}
\end{table*}

\begin{figure}
    \centering
    \includegraphics[width=0.85\linewidth]{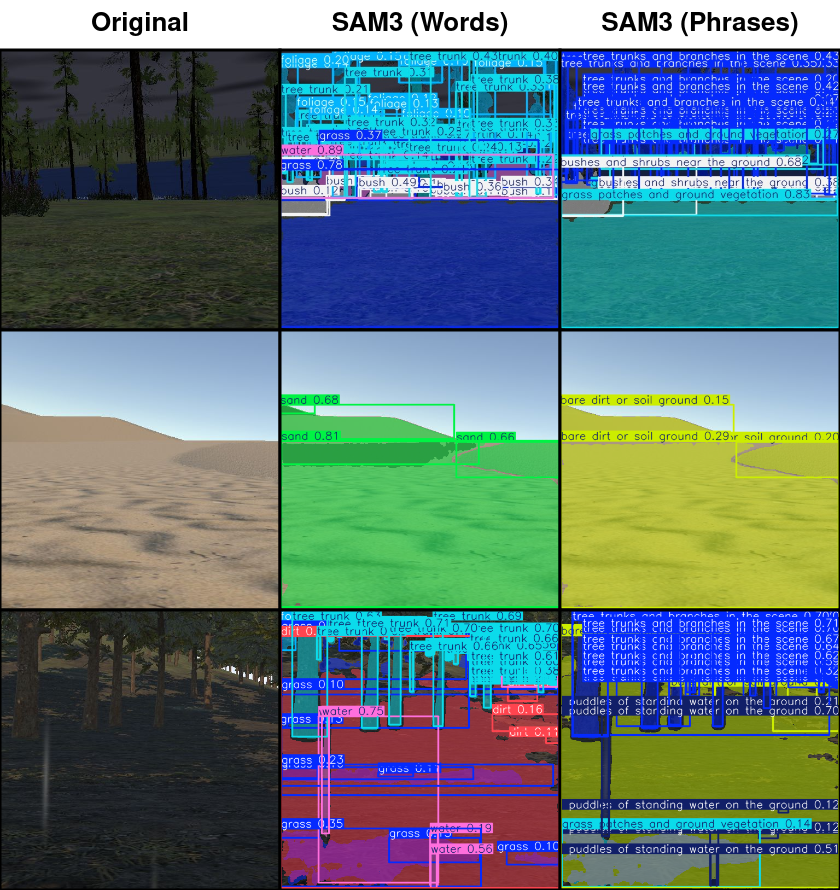}
    \caption{Qualitative comparison of SAM3 segmentation across terrain density and environmental conditions. From top to bottom: benign dense terrain, benign sparse terrain, and dense terrain with adverse weather. Phrase-based prompting produces more coherent terrain-level segmentation across all settings, while class-token prompting yields finer-grained but more fragmented detections, particularly in dense and visually degraded environments.}
    \label{fig:qualitativeSAMseg}
\end{figure}

\subsubsection*{Quantitative assessment} To quantitatively assess how prompt formulation influences SAM3 segmentation behavior in unstructured off-road environments, we analyze box-level outputs across consecutive video frames. Here, we adopt a set of box-level metrics that collectively characterize segmentation granularity, temporal stability, and semantic coherence using only model outputs. All metrics are computed independently for class-token and phrase-based prompting and aggregated across scenes and camera views. We measure the average number of detections per frame as a proxy for segmentation fragmentation as:

\begin{equation}
    \text{BoxesPerFrame}
    = \frac{1}{T} \sum_{t=1}^{T} |B_t|,
\end{equation}

where $B_t$ denotes the set of detected bounding boxes at frame $t$ within the total number of frames, $T$. Given that off-road environments may cause excessive detections due to semantically continuous regions (grass, foliage, dirt) being fragmented into many localized instances, high detection density may indicate over-segmentation while lower values suggest more coherent region level segmentation. 

To evaluate temporal consistency, detections in consecutive frames are matched on a per-class basis using a greedy one-to-one assignment based on intersection-over-union (IoU): 

\begin{equation}
    \text{IoU}(b_i, b_j)
    = \frac{\text{area}(b_i \cap b_j)}{\text{area}(b_i \cup b_j)}.
\end{equation}

For matched detection pairs $\mathcal{M}$ between frames $t$ and $t + 1$, we compute the mean matched IoU: 

\begin{equation}
    \text{MatchedIoU}
    = \frac{1}{|\mathcal{M}|}
    \sum_{(i,j)\in\mathcal{M}}
    \text{IoU}(b_{t,i}, b_{t+1,j}).
\end{equation}

This metric is intended to capture how consistently individual regions are localized over time. High values indicate stable segmentation of persistent terrain elements and structures, while lower values suggest spatial drift or inconsistent grouping as the vehicle traverses the environment.

We also report the mean confidence score assigned to detections:

\begin{equation}
    \text{MeanConf}
    =
    \frac{1}{\sum_{t=1}^{T} |B_t|}
    \sum_{t=1}^{T}
    \sum_{b \in B_t}
    s_{t,i} ,
\end{equation}

where $B_t$ denotes the set of detected bounding boxes at frame $t$, $T$ represents the total number of frames, and $s_{t,i}$ is the confidence score associated with detection $b$.

Table \ref{tab:biome_metrics} provides the average boxes per frame, IoU, and mean confidence scores across the seven different terrains included within MUDrive. In densely vegetated environments such as forests, lakes, and taiga, phrase-based prompting substantially reduces detection density, indicating reduced fragmentation, while maintaining comparable temporal stability as measured by matched IoU. Sparse environments, like deserts, exhibit increased detection under phrase-based prompting, accompanied by higher confidence scores. This suggests improved semantic activation of broad terrain regions rather than over-segmentation. Across all biomes, temporal IoU remains high for both prompting strategies, indicating that prompt-induced differences primarily affect segmentation granularity rather than temporal consistency.

\subsubsection*{Manual Label Review} To assess the quality of the automated annotations, SAM3-generated labels and their corresponding mask overlays were visually reviewed in Label Studio. All dataset samples underwent review. The review considered images from multiple camera viewpoints, including the front-facing and overhead cameras, and examined annotations for terrain and environmental features such as trees, grass, and rocky or muddy surfaces. For overhead images, particular attention was given to the annotation of the vehicle near the center of the view. The review also focused on anomalies associated with simulated weather, which could introduce visible artifacts or occlusions in the camera images and interfere with segmentation. Annotations containing such errors were manually corrected when necessary, while SAM3 annotations judged to be accurate were retained without modification. This selective review preserved valid automated labels while addressing errors that could affect their usefulness for downstream perception and navigation tasks.

\section*{RECORDS AND STORAGE} 

\begin{figure}[ht!]
    \centering
    \includegraphics[width=0.9\linewidth]{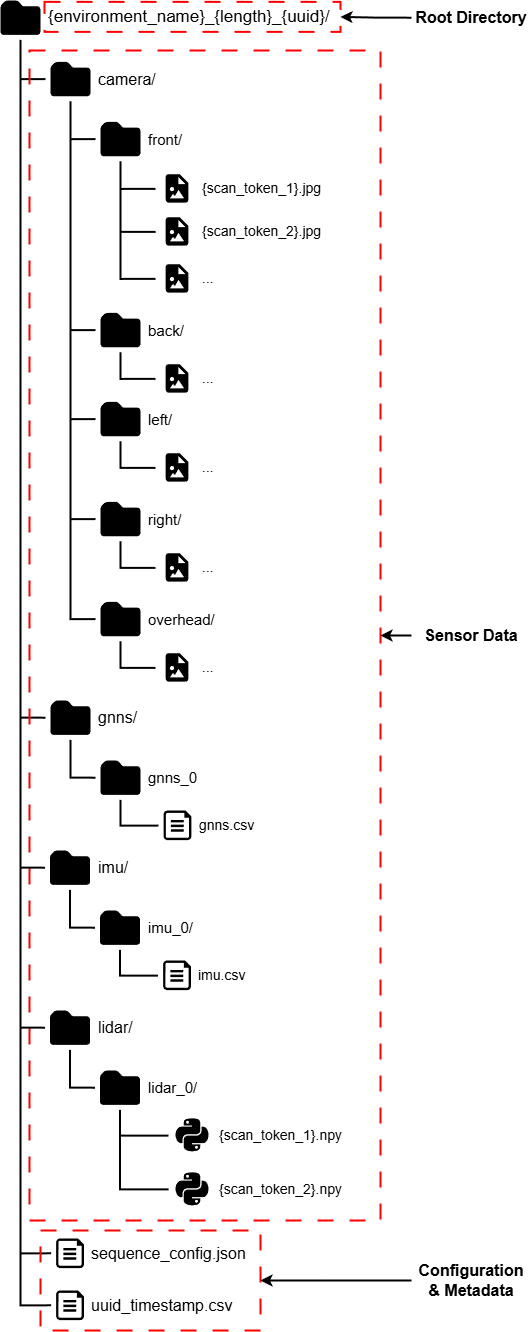}
    \caption{Detailed file tree visualization.}
    \label{fig:file_tree}
\end{figure}

Camera images are stored using lossy JPG compression (80\% quality factor) to reduce storage overhead while preserving visual fidelity. LiDAR point clouds are stored as NumPy arrays with no header and compressed using fixed-precision encoding, reducing floating-point resolution while maintaining centimeter scale accuracy. GNSS and IMU data are recorded as time-stamped CSV files. Together, these sensors provide a synchronized multimodal representation of each driving sequence. Each sequence collected during data collection is stored using the file structure indicated in Table \ref{tab:file_struct}. We also show the file tree in more detail in Figure \ref{fig:file_tree}.

\begin{table}[t]
    \caption{Dataset directory organization}
    \centering
    \footnotesize
        \begin{tabular}{ll}
        \textbf{Modality} & \textbf{Path / Files} \\ \hline
        Camera & camera/\{front,back,left,right,overhead\}/\{scan\_token.jpg\} \\
        GNSS   & gnss/gnss\_0/gnss.csv \\
        IMU    & imu/imu\_0/imu.csv \\
        LiDAR  & lidar/lidar\_0/\{scan\_token.npy\} \\
        Meta   & sequence\_config.json, uuid\_timestamp.csv
        \end{tabular}
    \label{tab:file_struct}
\end{table}

\section*{INSIGHTS AND NOTES} 

MUDrive supports the study of off-road autonomy under varied terrain, lighting, and weather conditions. Its synchronized camera, LiDAR, GNSS, and IMU data enable research on multimodal perception and sensor fusion, while its driving sequences provide opportunities to investigate how model performance changes as environmental conditions evolve. The dataset’s sequence-level fault designations also support the study of risk-aware perception and failure prediction, including the identification of conditions associated with collisions, terrain-induced immobilization, and weather-related failures.

Beyond the applications considered in this work, MUDrive could support research on domain adaptation across off-road environments, multimodal anomaly detection, and the use of historical sensor observations to anticipate vehicle failures. The multiple camera viewpoints may also facilitate studies of viewpoint-dependent perception, including comparisons between onboard and overhead observations. Researchers interested in robustness can use the environmental metadata to examine performance across biomes, weather conditions, and times of day.

Several considerations should be taken into account when using the dataset. First, MUDrive is generated in simulation, and differences between simulated and real-world sensor measurements, terrain appearance, and vehicle–environment interactions may affect the transfer of models to physical platforms. 

Additionally, the semantic annotations are generated using SAM3 and are therefore subject to errors associated with the selected prompts and challenging visual conditions. However, we combat some of the impacts of this using our manual label review process. In considering the labeling of the data, because failure categories are assigned at the sequence level, they do not by themselves identify the precise frame at which an event begins or ends.

Finally, users should account for the distribution of environmental conditions and sequence lengths when designing experiments. Clear conditions are more prevalent than some adverse weather conditions, and dynamic weather transitions occur in medium- and long-duration sequences. When evaluating generalization, researchers should also consider separating sequences from the same generated environment across training and evaluation sets carefully, as related sequences may share terrain characteristics.

\section*{SOURCE CODE AND SCRIPTS} 

The data was collected using Unity3D (Unity Editor 6.2) and UnitySensors(2.0.5) \cite{UnitySensors2025}. The scripts utilized to label and process the MUDrive dataset may be found here: \url{https://github.com/jcboone/MUDrive}. 

\section*{ACKNOWLEDGEMENTS}
Acknowledgment: This work was supported by Clemson University’s Virtual Prototyping of Autonomy Enabled Ground Systems (VIPR-GS), under Cooperative Agreement W56HZV-21-2-0001 with the US Army DEVCOM Ground Vehicle Systems Center (GVSC). 

DISTRIBUTION A. Approved for public release; distribution unlimited. OPSEC \#: 10374.
\\
\text{\hspace{1em}} The article authors have declared no conflicts of interest.
\\
\bibliographystyle{IEEEtran}
\bibliography{references}

\end{document}